\documentclass[10pt,twocolumn,letterpaper]{article}
\usepackage[pagenumbers]{cvpr}
\usepackage[T1]{fontenc}
\usepackage{booktabs,amsmath,amssymb,graphicx,algorithm,algpseudocode,xcolor}
\definecolor{cvprblue}{rgb}{0.21,0.49,0.74}
\usepackage[pagebackref,breaklinks,colorlinks,allcolors=cvprblue]{hyperref}
\usepackage[capitalize]{cleveref}

\def\confName{CVPR}
\def\confYear{2027}

\title{When Is Tagging Done? Coverage as a Progress and Stopping Signal for\\Annotating Retail Shelf Crops with an Unknown SKU List}
\author{Balakumaran Nandagopal\\Snap2Insight\\{\tt\small balakumaran.nandagopal@snap2insight.com}}

\begin{document}
\maketitle

\begin{abstract}
Labelling the product crops of shelf photographs raises two questions that accuracy curves do not answer: which
crops should a person look at next, and when can the team stop? The list of stock-keeping units (SKUs) is not
known in advance, and there is no labelled validation set. We describe a workflow used for this task in
production and evaluate it on three datasets. A classifier is retrained after every batch of labels; a fixed
gate on its top softmax probability and top-two margin flags crops for a person to label; and the fraction of
the pool that is not flagged, the \emph{coverage}, is shown after every round as the progress measure.
Annotation ends when the gate is empty. On two exhaustively labelled benchmarks, coverage reaches 99.9\% with
30\% and 33\% of the pool labelled; at that point 99.85\% and 99.55\% of the pool carries a correct label.
Coverage differs from the fraction of correctly labelled crops by the gate's unflagged errors minus its
unnecessary flags; the two can cancel while both are large. A coverage threshold tuned to leave at most 1\% of
one benchmark wrong does so on the other, where rules based on model agreement or batch accuracy do not, but
leaves 1.8\% wrong on a third pool made of crops that an earlier gate had flagged; a threshold of 0.999 leaves
under 1\% wrong in every run. The strictly empty gate is reached slowly and is not stable under retraining. Most
remaining errors are also made by a fully supervised classifier, and a random audit of 100 machine-labelled
crops often finds none. Two expectations were not borne out: mixing training crops with outlier images raises
early accuracy on the larger pools but was not needed for the gate to empty where we ablated it, and no score
among softmax, margin, energy and feature distance is consistently the best detector of crops needing a label.
We release the code, one benchmark and the per-round logs of every run.
\end{abstract}

\section{Introduction}

Retail image recognition runs on labelled product crops. A new category in a new retailer starts as a few
hundred shelf photographs; a detector cuts them into thousands of crops; and before any model can be trusted,
each crop needs the identity of the stock-keeping unit (SKU) it shows. Two properties make this different from
the textbook active-learning problem.

First, \emph{nobody has the class list}. Catalogues are incomplete and out of date, and the set of SKUs on the
shelves is found by looking at the shelves. The classifier's label space therefore grows during annotation,
and at any moment some crops in the pool belong to a SKU for which the model has no output. Most work on
active learning with unknown classes treats such examples as a nuisance to be filtered
out~\cite{ning2022lfosa,park2022mqnet}; in our setting they are what the annotators are looking for.

Second, \emph{the pool is the deliverable}. The team is asked for a correct label on every crop of this pool.
A crop is finished when a person has labelled it or when the model's label for it is right, and the natural
question at the end of each day is how much is left. Published active-learning curves are drawn against a
labelled test set that an annotation team does not have. The literature on stopping
criteria~\cite{zhu2010confidence,vlachos2008stopping,bloodgood2009stabilizing,pullarstrecker2024hitting} offers
label-free rules, but for fixed label sets and mostly for text.

This paper documents a workflow that answers both questions with one mechanism, and tests it. After each batch of
labels a classifier is fine-tuned on everything labelled so far. A crop is \emph{flagged} if the classifier's
top softmax probability is below a threshold or its top-two margin is small; the thresholds are constants,
because there is no held-out data to fit them on. The next batch is a diverse sample of the flagged crops.
The fraction of the pool that is not flagged is shown to the annotators as \emph{coverage}, and the project is
complete when nothing is flagged. Training uses label smoothing, mixup and a mixture of training crops with
outlier images whose target is blended towards uniform, which is the MixOE loss~\cite{zhang2023mixoe}. The
workflow was built for production use and has been used there for several years across varied product departments; no part of it was designed for this paper. Its ingredients are known: the gate is a confidence-and-margin
rule~\cite{settles2009survey}, selection is close to Cluster-Margin~\cite{citovsky2021clustermargin}, and
stopping at an empty gate is the maximum-uncertainty criterion of Zhu~\etal~\cite{zhu2008multi}. What we have
not found in the literature is the use of the passing fraction as a running, annotator-facing progress signal,
nor are we aware of an evaluation of a stopping signal while classes are still being discovered.

We evaluate the workflow by replaying it on fully labelled data, and we report what we found, including
where it contradicts what we believed when the system was built.

\begin{itemize}
\item \textbf{High coverage coincides with low pool error on benchmark data.} On two exhaustively labelled pools,
coverage reaches 99.9\% with 30\% and 33\% of the pool labelled, at which point 99.85\% and 99.55\% of the pool
carries a correct label and every SKU has been found. A strictly empty gate takes much longer to reach, is not
always reached, and is not stable under further retraining (\cref{sec:stop}).
\item \textbf{Coverage is informative but not a guarantee.} Coverage and the fraction of correctly labelled
crops differ by exactly the gate's silent errors minus its unnecessary flags (\cref{eq:identity}). The two terms
can cancel while both are large, and early in a project the gap is wide, with a sign that depends on the pool
(\cref{sec:coverage}).
\item \textbf{A coverage threshold transfers between the benchmarks, and not to the stress test.} With
thresholds chosen on one benchmark, rules that count flagged crops meet a 1\% error target on the other, where
rules based on model agreement, prediction change or batch accuracy miss it. On a stress-test pool assembled
from crops an earlier gate had flagged, every rule misses with its transferred threshold; a stricter coverage
threshold of 0.999 meets the target in every run on all three pools (\cref{sec:rules}).
\item \textbf{Most remaining errors are shared with a supervised reference, and audits rarely see them.} Of
the distinct crops the gate leaves wrong, 60--90\% are also misclassified, almost always with the same wrong
label, by an out-of-fold classifier trained with full supervision, against 6--20\%
for other crops the workflow found difficult. A random audit of 100 auto-labelled crops finds none of them
in 35--83\% of cases.
\item \textbf{Two expectations were not borne out.} On the benchmark where we ablated it, the gate empties
equally well without outlier mixup; the term raises accuracy at early label counts on the larger pools, and we
found no consistent advantage at the label budget (\cref{sec:mixoe}). Feature-distance scores are better
detectors than softmax scores on one dataset only, and top-$B$ selection by them is less label-efficient on
all three (\cref{sec:acq,sec:detect}).
\item \textbf{A benchmark and run logs.} We release the breakfast-bar dataset, the simulation code and the
per-round logs of every run.\footnote{Code: \url{https://github.com/snap2insight/sku-coverage-labelling}. Data:
\url{https://huggingface.co/datasets/snap2insight/sku-labelling-bars}.}
\end{itemize}

\section{Related work}
\label{sec:related}

\paragraph{Outlier exposure and mixing.}
Outlier exposure trains a classifier to be uniform on auxiliary outlier images~\cite{hendrycks2019oe}. MixOE
mixes in-distribution images with outliers and blends the target towards uniform in proportion, and was shown
to help where plain outlier exposure does not: detecting held-out classes of a fine-grained
dataset~\cite{zhang2023mixoe}. Related schemes mix with fractals while keeping the label~\cite{hendrycks2022pixmix},
synthesise outliers in feature space~\cite{du2022vos}, or mix towards an extra reject class for
misclassification detection~\cite{zhu2023openmix}. Our loss is MixOE's linear variant; what we add is its use
inside a labelling loop whose class set is growing, and a measurement of what it buys there.

\paragraph{Scores for novel and misclassified examples.}
Maximum softmax probability~\cite{hendrycks2017msp} has been followed by many post-hoc scores, among them
ODIN~\cite{liang2018odin}, Mahalanobis distance~\cite{lee2018mahalanobis}, energy~\cite{liu2020energy}, maximum
logit~\cite{hendrycks2022scaling}, ReAct~\cite{sun2021react}, ViM~\cite{wang2022vim} and nearest-neighbour
distance in feature space~\cite{sun2022knn}. For semantic shift between fine-grained classes, a well-trained
classifier with a simple score is hard to beat~\cite{vaze2022osr}, and large benchmarks find no single
winner~\cite{yang2022openood,zhang2024openood15}. Our detection results (\cref{sec:detect}) agree with this
picture and add the closed-loop view: whether a better detector labels a pool faster.

\paragraph{Active learning.}
Classical acquisition ranks the pool by least confidence, margin or entropy~\cite{settles2009survey}; batch
methods add diversity through core-sets~\cite{sener2018coreset}, gradient embeddings~\cite{ash2020badge},
mutual information~\cite{houlsby2011bald,kirsch2019batchbald}, margin-then-cluster
selection~\cite{citovsky2021clustermargin} or typicality~\cite{hacohen2022typiclust}. Careful re-evaluations
report that, once the training recipe is tuned, differences between acquisition functions are small and often
inside seed noise~\cite{munjal2022robust,luth2023pitfalls,beck2021effective}. We reach the same conclusion on
retail crops and do not claim a better acquisition function.

\paragraph{Unknown classes in the pool.}
Open-set active learning mostly assumes that examples of unknown classes are worthless and should not be
queried~\cite{du2021ccal,kothawade2021similar,ning2022lfosa,park2022mqnet,safaei2024eoal,mao2024neat}. The
opposite assumption, that unknown classes must be found, goes back to rare-category
discovery~\cite{pelleg2004rare,hospedales2013rare,haines2014rare} and has recently returned as active
generalised category discovery~\cite{ma2024agcd} and open-world active learning; ALOE~\cite{xie2024aloe} is the
closest method to ours, combining diversity sampling with an energy-based ranking that prioritises unknown
classes. We did not find a treatment of when to stop in these works.

\paragraph{Stopping criteria.}
Confidence-based stopping was studied for text annotation by Zhu~\etal~\cite{zhu2007active,zhu2008multi,zhu2010confidence},
who proposed maximum uncertainty (stop when no pool item exceeds an uncertainty threshold), overall uncertainty
(the pool mean), selected accuracy and classification change. Others watch for a drop in average confidence on
an unlabelled set~\cite{vlachos2008stopping}, convergence of uncertainty~\cite{laws2008stopping}, agreement of
successive models on a stop set~\cite{bloodgood2009stabilizing,bloodgood2013analysis}, committee
agreement~\cite{olsson2009intrinsic}, the mean top-two margin of the remaining
pool~\cite{mcdonald2020stopping}, or generalisation bounds~\cite{ishibashi2020stopping}. A recent comparison of
thirteen criteria finds that none dominates~\cite{pullarstrecker2024hitting}. Stopping when the pool itself is the
target is treated in~\cite{kottke2022transductive}, and recall-targeted rules are standard in technology-assisted
review~\cite{cormack2016engineering,lewis2021certifying,callaghan2020statistical}. To our knowledge all of these were proposed and tested with a fixed
label set. Our natural stop is a maximum-uncertainty rule with a composite probability-and-margin score; our contribution is to report the \emph{fraction}
of the pool that passes the gate as a running quantity, and to test it when classes are still being discovered.

\paragraph{Auto-labelling and selective classification.}
Coverage is the fraction of inputs a selective classifier accepts, and is studied jointly with the risk on the
accepted part~\cite{elyaniv2010selective,geifman2017selective,geifman2019selectivenet}. Threshold-based
auto-labelling uses the same word for the machine-labelled fraction of a dataset and bounds its error with
labelled validation data~\cite{vishwakarma2023tbal}; related systems pseudo-label confident
examples~\cite{wang2017ceal,qiu2023mcal}. The fraction of unlabelled examples whose confidence exceeds a threshold is
also the basis of Average Thresholded Confidence~\cite{garg2022atc}, which predicts accuracy under distribution
shift after fitting the threshold on labelled source data. In the theory of active learning the same object
appears as the region of disagreement: with a realisable hypothesis class, only points in that region need a
label, and its probability mass bounds the error~\cite{cohn1994improving,elyaniv2012perfect}. Our coverage is the
empirical, project-level counterpart of these quantities: human-labelled crops count as covered, the threshold
is fixed and not fitted, there is no guarantee, and the number is used as a progress signal while the class set grows.

\paragraph{Retail.}
Active learning for retail product recognition has been studied with closed label sets on a studio-style
dataset~\cite{griffioen2024retail}. Public data exist for fine-grained product recognition~\cite{peng2020rp2k,klasson2019grocery} and for dense
shelf detection~\cite{goldman2019sku110k}, but we know of no study of class discovery or
stopping on shelf crops.

\section{Setting}
\label{sec:setting}

\paragraph{The annotation task.}
A project starts with a set of shelf photographs of one product category in one retailer. A class-agnostic product
detector cuts every photograph into crops, giving a pool $\mathcal{U}$ of $N$ crops, each of which shows one
product facing. The goal is a correct SKU label on every crop of the pool; a classifier that generalises to
future photographs is a by-product. The task is therefore \emph{transductive}~\cite{kottke2022transductive}: the
pool is the test set, and a crop is finished either when a person has labelled it or when the current model's
label for it can be trusted.

\paragraph{The label space is not known.}
Nobody has the list of SKUs that occur in the pool. The classifier at round $t$ has one output per SKU that has
been labelled so far, $\mathcal{K}_t$, and $\mathcal{K}_t$ grows as annotators meet new products. A crop can
therefore be wrong for two different reasons: it belongs to a known SKU and is confused with a sibling, or it
belongs to a SKU the model has no output for (\emph{novel} crops). The second kind cannot be predicted correctly
at all, and softmax confidence is known to be unreliable on it~\cite{hendrycks2017msp,vaze2022osr}. Most
open-set active learning treats such examples as contamination to be kept out of the labelling
budget~\cite{ning2022lfosa,park2022mqnet,safaei2024eoal}; here they are the examples the annotators most need to
see.

\paragraph{Two questions.}
In each round the system must decide \emph{which} crops to send to the annotators, and the annotators must
decide \emph{whether another round is needed}. No labelled validation set exists to answer the second question:
every label that could be spent on validation is a label spent on the pool.

\section{Method}
\label{sec:method}

The workflow is the loop of \cref{alg:loop}. It has three parts: a training recipe used with a fixed softmax gate while the
class set grows, a fixed gate that turns the scores into a set of flagged crops, and a
coverage statistic computed from the size of that set.

\begin{algorithm}[t]
\caption{One annotation project. $p_1,p_2$ are the two largest softmax probabilities of a crop.}
\label{alg:loop}
\small
\begin{algorithmic}[1]
\State $\mathcal{L}\gets$ $B$ crops drawn at random; annotators label $\mathcal{L}$
\Loop
  \State $\mathcal{K}\gets$ SKUs present in $\mathcal{L}$; re-initialise the classifier head if $\mathcal{K}$ changed
  \State fine-tune on $\mathcal{L}$ with label smoothing, mixup and outlier mixup (\cref{eq:loss})
  \State $\mathcal{F}\gets\{x\in\mathcal{U}\setminus\mathcal{L}: p_1(x)<0.4 \text{ or } p_1(x)-p_2(x)<0.1\}$
  \If{$|\mathcal{F}|\le B$}
    \State $\mathcal{F}\gets\{x\in\mathcal{U}\setminus\mathcal{L}: p_1(x)<0.6 \text{ or } p_1(x)-p_2(x)<0.2\}$
  \EndIf
  \State report coverage $C\gets 1-|\mathcal{F}|/N$
  \If{$\mathcal{F}=\emptyset$} \textbf{stop} \EndIf
  \State $\mathcal{Q}\gets$ the crop nearest to each of $\min(B,|\mathcal{F}|)$ $k$-means centroids of $\mathcal{F}$
  \State annotators label $\mathcal{Q}$; $\mathcal{L}\gets\mathcal{L}\cup\mathcal{Q}$
\EndLoop
\end{algorithmic}
\end{algorithm}

\subsection{Training with outlier mixup}

The classifier is an ImageNet-21k-pretrained TResNet-M~\cite{ridnik2021tresnet} with a linear head over
$K=|\mathcal{K}_t|$ SKUs. Each mini-batch of labelled crops $(x_i,y_i)$ contributes three cross-entropy terms,
\begin{equation}
\label{eq:loss}
\begin{aligned}
\mathcal{L} ={}& \mathrm{CE}_{\epsilon}\bigl(f(x_i),\,y_i\bigr)
 + \mathrm{CE}\bigl(f(\tilde{x}_i),\,\tilde{y}_i\bigr)\\
 &+ \mathrm{CE}\bigl(f(r_i x_i+(1-r_i)\,o_i),\; r_i\,y_i+(1-r_i)\,\mathbf{u}\bigr),
\end{aligned}
\end{equation}
where $\mathrm{CE}_{\epsilon}$ uses label smoothing $\epsilon=0.1$, $(\tilde{x}_i,\tilde{y}_i)$ is a
mixup~\cite{zhang2018mixup} of two labelled crops, $o_i$ is an \emph{outlier} image drawn from a fixed set of
16{,}384 generic images unrelated to the product category, $\mathbf{u}$ is the uniform distribution over the $K$
classes and $r_i\sim\mathrm{Beta}(1,1)$. The third term is the linear variant of Mixture Outlier
Exposure (MixOE)~\cite{zhang2023mixoe}, which was proposed for out-of-distribution detection among fine-grained
classes; we adopt it unchanged. The term asks confidence to fall along the interpolation from a labelled crop towards an outlier image, where
outlier exposure~\cite{hendrycks2019oe} constrains the outlier images alone. We refer to it as \emph{outlier mixup}.

The model is trained for 30 epochs per round with the Lion optimiser~\cite{chen2023lion}, one warm-up epoch and
a cosine schedule. The backbone is carried over from the previous round. The head is re-initialised whenever
the SKU list changes, and trained on from its previous state otherwise. Full hyper-parameters are in the supplementary material.

\subsection{The gate}

A crop is \emph{flagged} when its top softmax probability is low or its top-two margin is small:
$p_1<\tau$ or $p_1-p_2<\mu$, with $(\tau,\mu)=(0.4,0.1)$. When this strict rule flags at most one batch of
crops, the gate switches to the relaxed pair $(0.6,0.2)$. The two-step ladder spends early rounds on crops
the model is most unsure of and tightens the standard once those are gone. The constants are fixed for every
dataset; none is fitted to held-out labels, because there are none.

The round's batch is chosen from the flagged crops by $k$-means with $\min(B,|\mathcal{F}|)$ centroids on
L2-normalised penultimate features, taking the flagged crop nearest to each centroid. The step is meant to spread
the batch over distinct sources of uncertainty and to avoid sending annotators many copies of the same facing.
Filtering on margin and then diversifying by clusters is the idea of
Cluster-Margin~\cite{citovsky2021clustermargin}, which clusters the pool once, hierarchically, and samples
across clusters; a further difference is that our
filter is an absolute threshold, so the candidate set shrinks as the model improves and can become empty, whereas
a top-$k$ filter never does.

\subsection{Coverage}

Unlabelled crops that are not flagged keep the model's label. We call a crop \emph{covered} if it is labelled or
unflagged, borrowing the term from selective classification~\cite{elyaniv2010selective,geifman2017selective}. With $N$ crops in the pool and
$\mathcal{F}_t$ the flagged set at round $t$,
\begin{equation}
C_t \;=\; 1-\frac{|\mathcal{F}_t|}{N}.
\end{equation}
$C_t$ is the fraction of the project that the system currently regards as done.
It costs nothing beyond the inference pass that the selection step needs anyway, it requires no labels, and it is the number shown to the annotation
team after every round. The loop ends by itself when the gate is empty ($C_t=1$), which is the
maximum-uncertainty stopping rule of Zhu~\etal~\cite{zhu2008multi,zhu2010confidence} applied to our gate; a team
can also stop at a lower target such as $C_t\ge 0.995$ when the last few crops are not worth a
retraining round each. The deployed display shows a rescaled and clipped version of $C_t$ that reads 100\% when
a handful of crops remain; every result in this paper uses the raw fraction.

\paragraph{What coverage can and cannot tell.}
Let $A_t$ be the \emph{system accuracy}: the fraction of pool crops whose current label, human or model, is
correct. If $\mathrm{FN}_t$ counts covered crops whose label is wrong (\emph{silent errors}) and
$\mathrm{FP}_t$ counts flagged crops whose label is in fact right, then
\begin{equation}
\label{eq:identity}
C_t-A_t \;=\; \frac{\mathrm{FN}_t-\mathrm{FP}_t}{N}.
\end{equation}
Coverage is thus a good estimate of system accuracy exactly when the gate's two error types cancel, and it is
pessimistic when the gate over-flags. At $C_t=1$ nothing is flagged and the residual error of the project equals the silent errors,
$1-A_t=\mathrm{FN}_t/N$. Whether that number is small is an empirical question about the gate, and the main
subject of \cref{sec:results}.

\section{Experimental protocol}
\label{sec:protocol}

We replay the workflow on three fully labelled retail datasets, with the labels hidden and revealed only when
the simulated annotators are asked for them. Each replay starts from the pretrained network and an empty label
set, exactly as a project does.

\paragraph{Datasets.}
\emph{Bars} is a benchmark set of breakfast and energy bars: 200 in-store shelf photographs from many stores,
in which every facing of a target SKU was labelled, giving 2{,}989 crops of 77 SKUs, many of them flavours of
one brand that differ in a colour band and a line of text. The 350 facings in these photographs that the
annotators could label only at brand level are left out. We release it with this paper. \emph{Chips} (salty snacks, 190 SKUs) was collected the same way, as an
exhaustively labelled benchmark over a fixed set of photographs and stores. \emph{Cleaning} (household cleaning
products, 224 SKUs) has a different origin, which matters for reading its results: its labels were collected with
the workflow of \cref{sec:method} itself, so its crops are the ones a gate once flagged. It is a pool skewed
towards hard crops, and we use it as a stress test. Chips and Cleaning are the real-shelf-crop parts of two
public SKU datasets~\cite{nandagopal2026photorealism}. \Cref{tab:data} gives the sizes. On Bars we split by
photograph: one photograph in five is held out, so no test crop shares a photograph with a pool crop. The other
two datasets come with a pool/test split; three Chips test crops belong to SKUs that never occur in the pool and
are left out of test accuracy. Class frequencies are long-tailed in all three, and the pool is the
only source of labels: a SKU that occurs once in the pool can only be learnt by labelling that crop.

\begin{table}[t]
\centering\small
\setlength{\tabcolsep}{4pt}
\begin{tabular}{lrrrrr}
\toprule
 & \multicolumn{2}{c}{pool} & \multicolumn{2}{c}{test} & \\
\cmidrule(lr){2-3}\cmidrule(lr){4-5}
dataset & crops & SKUs & crops & SKUs & $B$ / budget\\
\midrule
Bars & 2{,}479 & 77 & 510 & 74 & 128 / 1{,}280\\
Cleaning & 4{,}316 & 224 & 4{,}088 & 224 & 128 / 2{,}048\\
Chips & 8{,}972 & 187 & 8{,}987 & 190 & 256 / 3{,}072\\
\bottomrule
\end{tabular}
\caption{Datasets, batch size $B$ and label budget of the simulation. The production batch size is 128; Chips
uses 256 to bound the cost of the simulation.}
\label{tab:data}
\end{table}

\paragraph{Simulation.}
One run is one project with one random seed. The first batch is drawn at random and is the same for every method with the same seed. Each later round trains the
classifier, scores the pool and asks for at most $B$ labels. A gated run reaches its \emph{natural stop} when the gate is empty. On Bars this happens inside the label
budget; to compare methods at equal cost we then let the run continue with random batches up to the budget,
mark those rounds as past the stop, and use the part before the stop for everything that concerns stopping. All
other methods run to the budget. On Chips and Cleaning the budget ends before the gate empties, so a second set
of gated runs has no budget and supplies the stopping results; these are separate trainings and
differ from the budgeted runs of the same seed by training noise. We keep four endpoints apart: the first
round at which coverage passes a threshold, the natural stop, the budget, and, for two Chips runs that had not
emptied the gate after 59 and 60 rounds when we ended them for lack of time, the last round. Outlier images
are 16{,}384 random COCO~\cite{lin2014coco} training images.

\paragraph{What is measured.}
After every round we record: \emph{test accuracy} on the held-out crops; \emph{system accuracy} $A_t$, the
fraction of pool crops whose label is correct when labelled crops take the annotator's label and all others the
model's; the number of SKUs discovered; coverage $C_t$; and the silent errors, covered crops with a wrong label.
System accuracy is the quantity the annotation project is paid for, and with thousands of pool crops it is also
the better-resolved one. The model's logits on the pool and test set are stored for every round of every run, so
that all detection scores and all stopping rules are evaluated offline on identical trajectories.

\paragraph{Comparisons.}
(i)~\emph{Acquisition}: random; top-$B$ by least confidence, margin, entropy and
energy~\cite{settles2009survey,liu2020energy}; nearest-neighbour and Mahalanobis distance to the labelled
set~\cite{sun2022knn,lee2018mahalanobis}; core-set~\cite{sener2018coreset}; BADGE~\cite{ash2020badge};
Cluster-Margin-style selection (the $5B$ smallest margins, then $k$-means)~\cite{citovsky2021clustermargin};
and $k$-means alone. All use the training recipe of \cref{sec:method}, so that only the choice of crops
differs. (ii)~\emph{Training}: the gated workflow without outlier mixup, without mixup, without label smoothing,
without either kind of mixup, with classic outlier exposure~\cite{hendrycks2019oe} in place of outlier mixup, and with a
different outlier set; and two warm-start controls. (iii)~\emph{Gate}: the strict or the relaxed rule alone,
the probability or the margin criterion alone, random instead of $k$-means
selection inside the gate, a ranked version that always takes the $B$ crops closest to the gate, and a batch
topped up to $B$ with random crops.
(iv)~\emph{Stopping}: the rules of \cref{sec:related} replayed on stored trajectories; their definitions are
in the supplementary material.

\paragraph{Statistics.}
Bars is the development set: it has five seeds for the main comparisons and three for the rest, and every
threshold of every stopping rule is chosen on Bars and then applied unchanged to Chips and Cleaning (three
seeds each). Differences between methods are paired by seed and reported as the mean with two standard errors.
Before running the experiments we fixed a margin of one percentage point of test accuracy at matched label
counts: two methods are called equivalent if the mean and two standard errors around it lie inside that
margin, otherwise different if that interval excludes zero, and otherwise not distinguishable. This is the decision rule
we committed to, not a 95\% confidence interval: with three seeds, two standard errors cover about 82\% under
normality, and a Student-$t$ interval would be twice as wide. We therefore read single cells of the large
tables as exploratory and rest conclusions on effects that are large, repeat across label counts, or repeat
across datasets. Seeds measure the variation of training and sampling on a fixed pool; they are not replicates
of retailers, categories or collection projects, of which we have three. Test accuracy ``at $n$ labels'' is that of the last round with at most $n$ labels; gated runs
ask for fewer than $B$ crops in late rounds, so they are retrained more often than fixed-batch methods for
the same number of labels (14 rounds against 6 up to the stop on Bars). Comparisons are at equal labels, not at
equal compute, and differences between stopping points of different arms are descriptive, not paired tests. The predictions we recorded before
the runs, and how they fared, are listed in the supplementary material.

\section{Results}
\label{sec:results}

\subsection{Where the gate stops}
\label{sec:stop}

\begin{figure*}[t]
\centering
\includegraphics[width=0.9\linewidth]{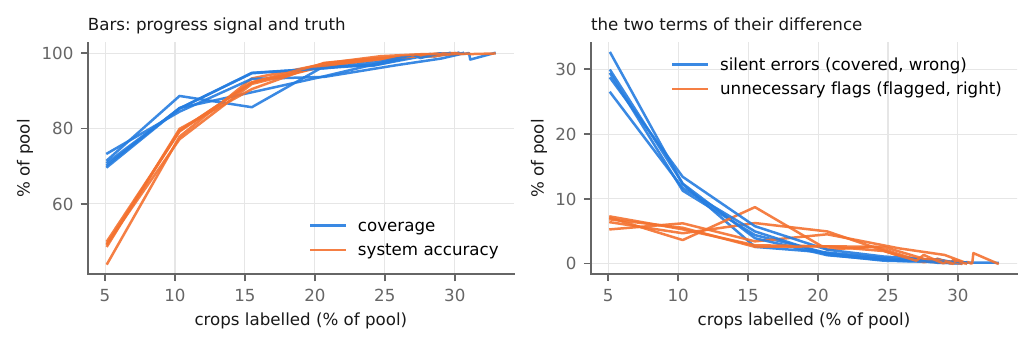}
\caption{The workflow on Bars, five seeds, up to the natural stop. \emph{Left:} coverage, the label-free
signal shown to annotators, and system accuracy, the fraction of pool crops whose human or model label is
correct. \emph{Right:} the two quantities whose difference separates them (\cref{eq:identity}): covered crops
with a wrong label and flagged crops whose label was already right.}
\label{fig:traj}
\end{figure*}

\begin{table*}[t]
\centering\small
\setlength{\tabcolsep}{5pt}
\resizebox{\textwidth}{!}{\begin{tabular}{llrrrrrrrrr}
\toprule
 & & & \multicolumn{2}{c}{effort} & \multicolumn{4}{c}{pool when the threshold is first met} & \multicolumn{2}{c}{test acc.}\\
\cmidrule(lr){4-5}\cmidrule(lr){6-9}\cmidrule(lr){10-11}
dataset & coverage $\geq$ & reached & labelled (\%) & rounds & correct (\%) & auto-labels correct (\%) & silent & SKUs missed & stop & all labelled\\
\midrule
Bars & 0.99 & 5/5 & 28.0 & 6 & 99.48 & 99.48 & 9.2 & 0.0 &  & \\
 & 0.999 & 5/5 & 30.1 & 11 & 99.85 & 99.82 & 3.2 & 0.0 &  & \\
 & 1 (empty gate) & 5/5 & 30.7 & 14 & 99.87 & 99.81 & 3.2 & 0.0 & 95.8 & 96.4\\
\addlinespace
Chips & 0.99 & 3/3 & 30.1 & 12 & 99.36 & 99.19 & 50.3 & 0.0 &  & \\
 & 0.999 & 3/3 & 33.2 & 19 & 99.55 & 99.35 & 38.7 & 0.0 &  & \\
 & 1 (empty gate) & 1/3 & 36.1 & 39 & 99.68 & 99.49 & 29.0 & 0.0 & 94.8 & 96.9\\
\addlinespace
Cleaning & 0.99 & 3/3 & 59.1 & 21 & 98.16 & 95.95 & 70.7 & 0.0 &  & \\
 & 0.999 & 3/3 & 66.7 & 33 & 99.44 & 98.38 & 23.3 & 0.0 &  & \\
 & 1 (empty gate) & 3/3 & 70.3 & 47 & 99.68 & 98.95 & 13.7 & 0.0 & 88.6 & 90.6\\
\bottomrule
\end{tabular}
}
\caption{Runs without a label budget: the first round at which coverage reaches 0.99, 0.999 and 1 (an empty
gate), mean over the seeds that reach it. \emph{Correct}: share of pool crops whose human or model label is
right, counting every human label as right. \emph{Auto-labels correct}: the same over the unlabelled, unflagged
crops only. \emph{Silent}: unlabelled crops that the gate accepts with a wrong label. The last two columns give
test accuracy at the end of the run and for a classifier trained on the fully labelled pool. Two of three Chips
runs had not emptied the gate when we ended them after 59 and 60 rounds; their last round enters the test
accuracy.}
\label{tab:stop}
\end{table*}

\Cref{fig:traj} shows the five Bars runs of the workflow. In the early rounds coverage rises much faster than the labelled share: each batch of labels removes several
times as many crops from the flagged set. The gate is empty after $761\pm28$ labels, 31\% of the pool. At that point all 77 SKUs have been
discovered, 99.87\% of the pool carries a correct label, and 3.2 crops on average are silent errors
(\cref{tab:stop}). Test accuracy at the stop is 95.8\%, against 96.4\% for a classifier trained on the whole
pool: the pool is almost completely right, and the classifier is still 0.6 points short of full
supervision on new photographs (2.0 points on Cleaning at its stop, 2.1 on Chips at the last round of its three
runs).

Chips behaves the same way at a larger scale up to the last few crops. Coverage reaches 0.999 in all three
runs at 33\% of the pool, with 99.55\% of the pool correct and every SKU found. Only one run then reached a
strictly empty gate, after 39 rounds and 36\% of the pool; the other two had not when we ended them after 59 and 60 rounds, at
40\% of the pool labelled and 99.7\% of it correct, while they were still flagging between 1 and 24 crops in each
of their last five rounds. Cleaning needs far
more. Its pool consists of crops that a gate once flagged in the project that collected it, and the gate does
not empty until 70\% of it is labelled. The result at that point is again a pool that is 99.7\% correct with
no SKU missed, but the saving over labelling everything is 30\%, not two thirds, and the labels the model
supplies are 98.9\% correct, not 99.8\%. This says how the workflow behaves on a pool of hard crops; it does not
say what share of an unfiltered collection of cleaning products would need labels.

\paragraph{The tail is long and the empty gate is not stable.}
Most of the rounds are spent on very few crops. From 99\% coverage to the empty gate, Bars takes 8 more rounds
for 2.7\% of the pool, Cleaning 26 rounds for 11\%, and the one Chips run that got there 28 rounds for 7\%. In
this tail the flagged set is mostly below 30 crops and is not monotone: a retrained classifier flags
crops its predecessor accepted, with occasional jumps to a hundred or more flagged crops (317 in one Chips round,
1 in the next). In one Cleaning run without a budget we continued past the first empty gate by labelling a random
batch and retraining, as the budgeted runs do on Bars; the following rounds flagged 31, 17 and 101 crops. The empty gate is
therefore a practical stopping point and not a fixed point of the procedure. What the tail buys is shown in
\cref{tab:stop}: stopping at 99\% coverage instead leaves 0.5\% of the pool wrong on Bars instead of 0.1\%,
0.7\% instead of 0.3\% on Chips (in the one run that emptied the gate), and 1.8\% instead of 0.3\% on Cleaning, where the tail is 11\% of the pool or
about 480 labels for about 66 fewer wrong crops.

\subsection{Is coverage a faithful progress signal?}
\label{sec:coverage}

\begin{table}[t]
\centering\footnotesize
\setlength{\tabcolsep}{3.5pt}
\setlength{\tabcolsep}{3.5pt}\begin{tabular}{llrrrrrr}
\toprule
 & lab.\,(\%) & rds & $C{-}A$ & $|C{-}A|$ & max & gross & rec.\\
\midrule
Bars & 0--10 & 1 & $+22.8$ & 22.8 & 26.1 & 35.9 & 43\\
 & 10--20 & 2 & $+3.3$ & 5.0 & 8.7 & 13.2 & 44\\
 & 20--30 & 8 & $-0.7$ & 0.8 & 3.3 & 1.8 & 30\\
 & 30--50 & 4 & $-0.0$ & 0.1 & 1.5 & 0.2 & 4\\
\addlinespace
Chips & 0--10 & 3 & $-8.1$ & 8.1 & 11.0 & 20.4 & 78\\
 & 10--20 & 4 & $-3.6$ & 3.6 & 6.4 & 8.0 & 53\\
 & 20--30 & 4 & $-1.2$ & 1.2 & 4.8 & 2.7 & 28\\
 & 30--50 & 41 & $+0.2$ & 0.3 & 1.5 & 0.5 & 5\\
\addlinespace
Cleaning & 0--10 & 3 & $+10.9$ & 10.9 & 15.4 & 30.6 & 66\\
 & 10--20 & 3 & $+3.1$ & 3.1 & 5.2 & 28.5 & 55\\
 & 20--30 & 4 & $+3.4$ & 4.0 & 7.6 & 21.0 & 39\\
 & 30--50 & 6 & $+2.5$ & 2.8 & 6.3 & 11.3 & 26\\
 & 50--100 & 31 & $+0.4$ & 0.6 & 3.2 & 1.7 & 11\\
\bottomrule
\end{tabular}

\caption{Coverage $C$ against system accuracy $A$ by phase of the project, in points (per seed, then averaged).
\emph{Gross} is the share of the pool that is a silent error or an unnecessary flag, the two terms whose
difference is $C-A$. \emph{Max}: largest $|C-A|$ of any seed and round in the bin. \emph{Rec.}: recall, the share (\%) of wrong predictions on unlabelled crops that the gate flags. \emph{Lab.}: labelled share of the pool; \emph{rds}: rounds in the bin, which weights the long tail heavily (41 on Chips). Four of five Bars seeds reach the 30--50\% bin.}
\label{tab:phase}
\end{table}

Coverage and system accuracy share the labelled part of the pool, so their agreement late in a project is
partly mechanical. Writing $U_t$ for the number of unlabelled crops, $q_t$ for the unflagged share of them and
$a_t$ for the classifier's accuracy on them, $C_t - A_t = (U_t/N)(q_t - a_t)$: the gap is the gap on the
unlabelled crops, scaled by how many are left. And by \cref{eq:identity} it is a difference of two error
counts that can cancel. \Cref{tab:phase} therefore reports, next to the signed and absolute gap, the gross
disagreement (silent errors plus unnecessary flags) and the recall of the gate.

Three things stand out. \emph{The sign of the early gap depends on the pool.} After the first random batch
on Bars coverage is 23 points above system accuracy: many SKUs are still unseen, the classifier is confidently
wrong about many of their crops, and the gate catches 43\% of the wrong predictions. On Chips,
with its smaller first batch relative to the pool, the gate catches 78\% of the errors and flags many correct
predictions as well, so mean coverage is 6 to 10 points \emph{below} system accuracy in the first three rounds. On Cleaning it starts 12
points above. \emph{The gap closes as the unlabelled remainder shrinks.} Beyond 30\% of the pool labelled the
mean absolute gap is 0.1 points on Bars and 0.3 on Chips, and beyond 50\% it is 0.6 on Cleaning. \emph{A
small gap does not mean a good gate.} At the sixteenth round on Cleaning, with 47.5\% labelled, mean coverage is 94.3\% and mean system accuracy
94.2\%; yet 4.3\% of the pool are silent errors, another 4.3\% are unnecessary flags, and the gate catches one
wrong prediction in four. The two numbers agree because two errors of equal size cancel.

Coverage is thus a measure of progress whose calibration against quality is good late on pools of ordinary
difficulty, cautious early on Chips, and optimistic early on Bars and for most of the run on Cleaning. Nothing in
the signal itself says which regime a project is in.

\paragraph{What the silent errors are.}
For each dataset we trained a reference classifier with full supervision in five folds grouped by photograph
and predicted every pool crop out of fold, that is from a model trained on the labels of the other four folds. Its pool accuracy is 97.5\% on Bars, 96.2\% on Chips and 88.4\% on
Cleaning. \Cref{tab:oof} asks how often this reference is wrong on four groups of crops. On crops the
workflow auto-labels correctly it is wrong about 1\% of the time. On crops the workflow got wrong at some round
and later corrected, either because the gate flagged them and a person labelled them or because a later
classifier fixed them, it is wrong 6--14\% and 17--20\% of the time respectively: these are difficult crops, and the two groups
overlap. On the silent errors that
remain at the end it is wrong 60\% (Bars, 10 distinct crops), 86\% (Chips, 44) and 90\% (Cleaning, 29) of
the time, and where both are wrong they give the same wrong SKU in all but one case (11 of 11 occurrences on
Bars, 64 of 65 on Chips, 38 of 38 on Cleaning). Most residual errors are thus crops on which a classifier
trained with full supervision reaches the same answer as the workflow and both disagree with the reference
annotation, which suggests that more labels would not remove them. They are not a fixed set, however: only 0
of 10, 10 of 44 and 3 of 29 are silent errors in every seed. Visually
near-identical SKUs, facings too occluded or damaged to tell apart, errors shared by two models with the same
architecture and pretraining, and mistakes in the reference labels would all produce this pattern; we could
not re-annotate the crops and cannot separate these causes.

\begin{table}[t]
\centering\footnotesize
\setlength{\tabcolsep}{3.5pt}
\begin{tabular}{lrrr}
\toprule
group & Bars & Chips & Cleaning\\
\midrule
residual silent errors & 60.0 (10) & 86.4 (44) & 89.7 (29)\\
caught by the gate & 5.7 (1{,}079) & 7.8 (4{,}027) & 13.9 (3{,}558)\\
resolved later & 18.6 (145) & 19.9 (973) & 16.8 (2{,}280)\\
auto-correct & 0.8 (2{,}260) & 0.5 (6{,}967) & 1.1 (2{,}085)\\
\midrule
all pool crops & 2.5 & 3.8 & 11.6\\
\bottomrule
\end{tabular}

\caption{Share of crops on which a fully supervised out-of-fold classifier is wrong (\%), with the number of
distinct pool crops in each group over all seeds in parentheses. \emph{Residual}: silent errors at the end of
the run. \emph{Caught}: wrong and flagged at some round, later labelled. \emph{Resolved}: wrong and unflagged
at some round after the third, later right. \emph{Auto-correct}: unlabelled, unflagged and right at the end.}
\label{tab:oof}
\end{table}

\paragraph{A random audit rarely sees them.}
At the end of the run the error rate among auto-labelled crops is 0.19\% on Bars, 0.46\% on Chips and 1.05\%
on Cleaning. A uniform random audit of $m$ of these $M$ crops, $S$ of them wrong, finds at least one error
with probability $1-\binom{M-S}{m}/\binom{M}{m}$. For $m=100$, averaged over seeds, this is 0.17, 0.37 and 0.65: on Bars five audits
in six come back clean although errors remain, and even 300 crops leave a 57\% chance of a clean audit. A
small audit can show that a pool is not badly wrong. It cannot certify the error rates this workflow reaches.

\subsection{Stopping rules compared}
\label{sec:rules}

\begin{table}[t]
\centering\footnotesize
\setlength{\tabcolsep}{2.5pt}
\resizebox{\linewidth}{!}{\begin{tabular}{lrrrrrrr}
\toprule
 & & \multicolumn{2}{c}{Bars (tuned)} & \multicolumn{2}{c}{Chips} & \multicolumn{2}{c}{Cleaning}\\
\cmidrule(lr){3-4}\cmidrule(lr){5-6}\cmidrule(lr){7-8}
rule & thr. & lab. & err. & lab. & err. & lab. & err.\\
\midrule
coverage $\geq c$ & 0.99 & 28 & 0.5 & 30 & 0.6 & 59 & \textbf{1.8}$^{3}$\\
strict-gate coverage $\geq c$ & 0.999 & 29 & 0.4 & 31 & 0.6 & 59 & \textbf{1.7}$^{3}$\\
max.\ uncertainty $\leq u$~\cite{zhu2008multi} & 0.6 & 29 & 0.3 & 33 & 0.5 & 60 & \textbf{1.6}$^{3}$\\
mean uncertainty $\leq u$~\cite{zhu2008multi} & 0.12 & 28 & 0.5 & 25 & \textbf{1.5}$^{2}$ & 56 & \textbf{3.0}$^{3}$\\
confidence deficit $\leq u$, after~\cite{vlachos2008stopping} & 0.08 & 28 & 0.5 & 25 & \textbf{1.5}$^{2}$ & 52 & \textbf{4.3}$^{3}$\\
batch accuracy $\geq a$~\cite{zhu2008multi} & 0.8 & 29 & 0.4 & 26 & \textbf{1.3}$^{2}$ & 63 & \textbf{1.0}$^{1}$\\
prediction change $\leq d$~\cite{zhu2008multi} & 0.01 & 28 & 0.6 & 25 & \textbf{1.3}$^{3}$ & 59 & \textbf{1.7}$^{3}$\\
agreement $\kappa \geq k$, 3 rounds~\cite{bloodgood2009stabilizing} & 0.9 & 28 & 0.6 & 20 & \textbf{2.5}$^{3}$ & 36 & \textbf{11.6}$^{3}$\\
no new SKU for $k$ batches & 3 & 28 & 0.4 & 30 & 0.7 & 47 & \textbf{6.4}$^{3}$\\
fixed labelled fraction & 0.26 & 28 & 0.6 & 28 & 0.9 & 27 & \textbf{18.9}$^{3}$\\
\bottomrule
\end{tabular}
}
\caption{Stopping rules that need no labels beyond those already collected, replayed on the same trajectories
of the gated workflow, for a target of at most 1\% of the pool wrong. Each threshold is the one that stops
earliest on Bars with every seed on target, and is then frozen. \emph{lab.}: share of the pool labelled when
the rule fires (\%); \emph{err.}: share of the pool wrong at that point (\%, mean over seeds). Bold: the target
is missed, with the number of seeds that miss as a superscript (of three).}
\label{tab:rules}
\end{table}

A stopping rule is a decision with two costs: labels spent after the target quality was reached, and stopping
before it. \Cref{tab:rules} replays ten rules on the stored trajectories of the gated workflow for a target
of at most 1\% of the pool wrong; the 5\% target is in the supplementary material. The comparison is
conditional on this workflow: it says which signal to stop on given these trajectories, not how each rule
fares with the acquisition method it was proposed for. Every rule uses only what is known at the round where
it fires.

All rules can be tuned to work on Bars, where an oracle that knows the labels would stop at 25--29\% of the
pool. Frozen and moved to Chips, the rules that count flagged crops (coverage at either gate tier, and the
maximum-uncertainty rule, which is the probability half of our gate) meet the target in all three runs, at
30--33\% of the pool against an oracle stop at 27--29\%. So do waiting for three batches without a new SKU and,
on this pool, simply labelling the same fraction as on Bars. The rules that summarise the whole pool or compare
successive models do not: mean uncertainty, confidence deficit, batch accuracy, prediction change and model
agreement stop at 20--26\% of the pool with 1.3--2.5\% of it wrong.

On Cleaning no rule meets the 1\% target with the threshold chosen on Bars. The misses differ in size. The
coverage rules stop at 59\% of the pool with 1.7--1.8\% wrong on average and every run above target (worst
2.1\%), three points of labelling before the oracle. Batch accuracy
comes closest (1.03\% wrong at 63\% labelled, one run of three above target), and it misses on Chips. Model
agreement stops at 36\% with 11.6\% of the pool wrong and the no-new-SKU rule at 47\% with 6.4\%: the classifier
becomes stable, and new SKUs stop appearing, long before the hard crops are right. A fixed labelled fraction
stops with 19\% wrong. No rule is safe on all three pools with a threshold tuned for earliest stopping on Bars. Of the rules that hold on
Chips, the three that count flagged crops miss by the least on Cleaning (1.6--1.8\%). Their failure there is
not visible in the signal: at 99\% coverage on Cleaning, 71 of the 79 wrong crops in the pool are unflagged,
and the model-supplied labels are 4.1\% wrong, against 1.8\% for the pool as a whole.

A stricter threshold does hold. Coverage of at least 0.999 leaves 0.15\%, 0.45\% and 0.56\% of the pool wrong
(worst run 0.65\%) at 30\%, 33\% and 67\% labelled, and meets the 1\% target in all eleven runs
(\cref{tab:stop}). This is an observation made after the fact, not a threshold tuned on one pool and tested
on the others, and on Cleaning it costs eight more points of labelling than 0.99. The 2\% target, which we do
not tabulate, gives the same picture as the 1\% target: coverage, maximum uncertainty and the no-new-SKU rule hold on Chips
and every rule misses on Cleaning.

\subsection{Which crops to label}
\label{sec:acq}

\begin{figure}[t]
\centering
\includegraphics[width=0.85\linewidth]{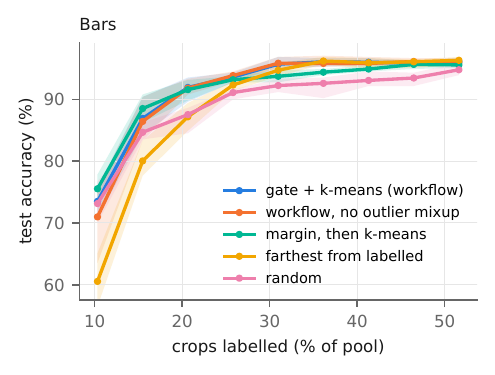}
\caption{Test accuracy against labelling effort on Bars for five ways of choosing the next batch, all with
the same training recipe (mean of five seeds; bands show the range). Gated runs continue with random batches
after their natural stop at 31\% of the pool.}
\label{fig:acq}
\end{figure}

\begin{table*}[t]
\centering\footnotesize
\setlength{\tabcolsep}{4pt}
\resizebox{\textwidth}{!}{\begin{tabular}{lrrrrrrr}
\toprule
 & \multicolumn{4}{c}{test accuracy at labels} & & \multicolumn{2}{c}{pool at budget}\\
\cmidrule(lr){2-5}\cmidrule(lr){7-8}
 & 256 & 512 & 768 & 1{,}280 & mean & correct & silent\\
\midrule
full workflow & 73.5 & 91.9 & 95.7 & 96.1 & & 99.91 & 2.0\\
\midrule
\multicolumn{8}{l}{\emph{selection, same training}}\\
random & $-0.4$\,{\scriptsize$\pm$2.7} & $\mathbf{-4.4}$\,{\scriptsize$\pm$2.7} & $\mathbf{-3.5}$\,{\scriptsize$\pm$1.2} & $\mathbf{-1.3}$\,{\scriptsize$\pm$0.8} & $\mathbf{-2.5}$\,{\scriptsize$\pm$0.9} & 98.71 & 11.2\\
margin, top-$B$ & $-1.3$\,{\scriptsize$\pm$8.5} & $+0.1$\,{\scriptsize$\pm$2.6} & $-0.4$\,{\scriptsize$\pm$1.0} & $+0.5$\,{\scriptsize$\pm$0.7} & $-0.3$\,{\scriptsize$\pm$1.8} & 99.95 & 1.3\\
least confidence, top-$B$ & $\mathbf{-8.2}$\,{\scriptsize$\pm$4.5} & $-2.9$\,{\scriptsize$\pm$6.3} & $-1.2$\,{\scriptsize$\pm$1.5} & $-0.2$\,{\scriptsize$\pm$0.5} & $\mathbf{-2.5}$\,{\scriptsize$\pm$1.7} & 99.93 & 1.7\\
entropy, top-$B$ & $\mathbf{-10.0}$\,{\scriptsize$\pm$7.0} & $\mathbf{-4.2}$\,{\scriptsize$\pm$3.8} & $\mathbf{-2.0}$\,{\scriptsize$\pm$0.6} & $-0.1$\,{\scriptsize$\pm$0.3} & $\mathbf{-3.4}$\,{\scriptsize$\pm$2.0} & 99.92 & 2.0\\
energy, top-$B$ & $\mathbf{-9.7}$\,{\scriptsize$\pm$0.6} & $\mathbf{-3.5}$\,{\scriptsize$\pm$3.1} & $\mathbf{-1.8}$\,{\scriptsize$\pm$0.3} & $+0.1$\,{\scriptsize$\pm$0.6} & $\mathbf{-3.1}$\,{\scriptsize$\pm$0.8} & 99.97 & 0.7\\
nearest-neighbour distance, top-$B$ & $\mathbf{-12.9}$\,{\scriptsize$\pm$3.7} & $\mathbf{-4.7}$\,{\scriptsize$\pm$1.4} & $-1.0$\,{\scriptsize$\pm$1.2} & $+0.2$\,{\scriptsize$\pm$0.6} & $\mathbf{-3.7}$\,{\scriptsize$\pm$0.9} & 99.98 & 0.4\\
Mahalanobis, top-$B$ & $\mathbf{-14.2}$\,{\scriptsize$\pm$4.1} & $\mathbf{-8.9}$\,{\scriptsize$\pm$2.1} & $\mathbf{-2.6}$\,{\scriptsize$\pm$1.5} & $+0.1$\,{\scriptsize$\pm$0.6} & $\mathbf{-5.3}$\,{\scriptsize$\pm$0.7} & 99.99 & 0.0\\
neighbour distance, frozen features & $\mathbf{-9.5}$\,{\scriptsize$\pm$4.6} & $\mathbf{-3.9}$\,{\scriptsize$\pm$3.8} & $\mathbf{-3.1}$\,{\scriptsize$\pm$1.9} & $\mathbf{-1.2}$\,{\scriptsize$\pm$0.5} & $\mathbf{-3.8}$\,{\scriptsize$\pm$0.8} & 98.95 & 11.3\\
core-set & $\mathbf{-6.3}$\,{\scriptsize$\pm$3.9} & $+1.2$\,{\scriptsize$\pm$2.9} & $-1.0$\,{\scriptsize$\pm$1.8} & $-0.2$\,{\scriptsize$\pm$0.7} & $-1.2$\,{\scriptsize$\pm$1.7} & 99.97 & 0.7\\
BADGE & $-2.4$\,{\scriptsize$\pm$3.8} & $-0.3$\,{\scriptsize$\pm$1.4} & $\mathbf{-1.6}$\,{\scriptsize$\pm$0.8} & $+0.1$\,{\scriptsize$\pm$0.3} & $\mathbf{-0.9}$\,{\scriptsize$\pm$0.9} & 99.92 & 1.7\\
Cluster-Margin style & $+2.0$\,{\scriptsize$\pm$2.8} & $-0.4$\,{\scriptsize$\pm$1.2} & $\mathbf{-2.0}$\,{\scriptsize$\pm$1.4} & $\mathbf{-0.5}$\,{\scriptsize$\pm$0.5} & $-0.4$\,{\scriptsize$\pm$0.6} & 99.75 & 2.4\\
neighbour distance, then $k$-means & $\mathbf{-1.9}$\,{\scriptsize$\pm$1.9} & $+0.2$\,{\scriptsize$\pm$3.4} & $\mathbf{-1.4}$\,{\scriptsize$\pm$0.4} & $-0.4$\,{\scriptsize$\pm$0.8} & $-0.8$\,{\scriptsize$\pm$1.6} & 99.70 & 4.7\\
$k$-means only & $-0.7$\,{\scriptsize$\pm$0.9} & $\mathbf{-2.4}$\,{\scriptsize$\pm$2.1} & $\mathbf{-3.1}$\,{\scriptsize$\pm$0.6} & $-1.6$\,{\scriptsize$\pm$2.3} & $\mathbf{-2.1}$\,{\scriptsize$\pm$0.7} & 98.70 & 13.7\\
\midrule
\multicolumn{8}{l}{\emph{gate variants}}\\
random inside the gate & $\mathbf{-2.0}$\,{\scriptsize$\pm$1.6} & $-0.6$\,{\scriptsize$\pm$2.3} & $+0.0$\,{\scriptsize$\pm$0.2} & $-0.2$\,{\scriptsize$\pm$0.4} & $-0.6$\,{\scriptsize$\pm$0.9} & 99.89 & 2.3\\
strict tier only & $+0.6$\,{\scriptsize$\pm$2.0} & $-0.3$\,{\scriptsize$\pm$4.1} & $\mathbf{-1.4}$\,{\scriptsize$\pm$0.6} & $-0.4$\,{\scriptsize$\pm$0.8} & $-0.4$\,{\scriptsize$\pm$0.6} & 99.78 & 4.7\\
relaxed tier only & $+1.6$\,{\scriptsize$\pm$4.9} & $+0.3$\,{\scriptsize$\pm$1.7} & $-0.5$\,{\scriptsize$\pm$1.2} & $-0.5$\,{\scriptsize$\pm$1.1} & $+0.2$\,{\scriptsize$\pm$0.4} & 99.91 & 1.7\\
probability criterion only & $\mathbf{-3.2}$\,{\scriptsize$\pm$2.8} & $-1.2$\,{\scriptsize$\pm$2.2} & $-1.5$\,{\scriptsize$\pm$1.8} & $+0.3$\,{\scriptsize$\pm$0.8} & $-1.2$\,{\scriptsize$\pm$1.3} & 99.83 & 4.3\\
margin criterion only & $\mathbf{-3.0}$\,{\scriptsize$\pm$1.3} & $-0.2$\,{\scriptsize$\pm$1.2} & $\mathbf{-1.1}$\,{\scriptsize$\pm$1.0} & $+0.2$\,{\scriptsize$\pm$0.8} & $\mathbf{-0.8}$\,{\scriptsize$\pm$0.7} & 99.77 & 5.7\\
always $B$ nearest the gate & $\mathbf{-3.3}$\,{\scriptsize$\pm$3.3} & $+0.3$\,{\scriptsize$\pm$3.0} & $-1.0$\,{\scriptsize$\pm$1.1} & $+0.1$\,{\scriptsize$\pm$0.3} & $-0.8$\,{\scriptsize$\pm$1.2} & 99.92 & 2.0\\
batch filled to $B$ at random & $-0.7$\,{\scriptsize$\pm$0.9} & $+0.7$\,{\scriptsize$\pm$3.2} & $-1.0$\,{\scriptsize$\pm$1.8} & $+0.3$\,{\scriptsize$\pm$0.3} & $-0.3$\,{\scriptsize$\pm$1.1} & 99.87 & 3.0\\
\bottomrule
\end{tabular}
}
\caption{Selection rules on Bars with the training recipe held fixed. First row: test accuracy of the full
workflow (\%). Other rows: paired difference to it in points, mean over seeds $\pm$ two standard errors (five
seeds for random, nearest-neighbour distance and Cluster-Margin style; three otherwise). \emph{mean}: the same
for the average over 256, 512, 768, 1{,}024 and 1{,}280 labels. Bold: the interval excludes zero and does not
fit inside the one-point equivalence margin. With three seeds most intervals are wide; the many cells are not
corrected for multiple comparisons. Last two columns: share of the pool correct (\%) and silent errors at
1{,}280 labels.}
\label{tab:acq}
\end{table*}

\Cref{fig:acq,tab:acq} compare selection rules under one training recipe. Three groups emerge.

\emph{Clearly worse.} Random sampling is 4.4 points behind at 512 labels and leaves 1.3\% of the pool wrong
at the full budget, where the gate leaves 0.1\%. $k$-means on the features without any uncertainty ends with the same pool
accuracy as random (98.7\%). Top-$B$ selection by feature distance is far behind early ($-12.9$ points at 256 labels
for the distance to the nearest labelled crop, $-14.2$ for Mahalanobis distance) and catches up only near the
budget, where it leaves the fewest silent errors of all. Top-$B$ entropy, least confidence and energy lose 8
to 10 points at 256 labels.

\emph{Not distinguishable from the workflow.} Top-$B$ margin, core-set after the first round and BADGE
are not separated from the gated workflow at most label counts, and none shows a consistent advantage; BADGE is 1.6 points behind
at 768 labels. Cluster-Margin-style selection is 2.0, 1.1 and 0.5 points behind at 768, 1{,}024 and 1{,}280
labels, although its mean over the curve is equivalent. With three
seeds the intervals for margin and core-set are too wide to call them equivalent. We had predicted that plain
margin sampling would not be worse, and we cannot show that it is.

\emph{Inside the gate.} Choosing flagged crops at random in place of $k$-means costs 2.0 points at 256 labels
and nothing detectable afterwards, and the gate empties at the same place ($764\pm16$ labels). All four
reduced gates also empty on Bars. The strict tier alone and the margin criterion alone stop about 100--120
labels earlier ($638\pm30$ and $658\pm18$) and leave 4.7 and 5.7 silent errors at the budget against 2.0 for
the full gate; the relaxed tier alone ($735\pm13$, 1.7) and the probability criterion alone ($756\pm35$, 4.3)
stop near the full gate. Both single-criterion gates are about 3 points behind at 256 labels. These are Bars results; the diversity step inside the gate, in particular, is supported only by the
first rounds of one dataset.

The picture on the other two datasets is the same for the arms we ran there (\cref{tab:cross}): random
sampling and distance-based top-$B$ selection are 5 to 9 points behind at 512 labels, and random
sampling still misses four to five SKUs at the full budget. Cluster-Margin-style selection is 2.5 points behind at 512 labels on Chips
and equivalent at 1{,}024 and 2{,}048.

\begin{table}[t]
\centering\footnotesize
\setlength{\tabcolsep}{2.5pt}
\resizebox{\linewidth}{!}{\begin{tabular}{lrrrrrrr}
\toprule
 & \multicolumn{4}{c}{test accuracy at labels} & & \multicolumn{2}{c}{pool at budget}\\
\cmidrule(lr){2-5}\cmidrule(lr){7-8}
 & 512 & 1{,}024 & 2{,}048 & 3{,}072 & mean & correct & silent\\
\midrule
full workflow & 72.1 & 88.0 & 94.7 & 95.5 & & 99.59 & 32.3\\
\midrule
\multicolumn{8}{l}{\emph{}}\\
no outlier mixup & $\mathbf{-4.2}$\,{\scriptsize$\pm$1.7} & $\mathbf{-2.5}$\,{\scriptsize$\pm$1.0} & $-0.3$\,{\scriptsize$\pm$0.5} & $+0.3$\,{\scriptsize$\pm$1.0} & $\mathbf{-1.6}$\,{\scriptsize$\pm$0.2} & 99.54 & 37.3\\
Cluster-Margin style & $\mathbf{-2.5}$\,{\scriptsize$\pm$0.6} & $-0.3$\,{\scriptsize$\pm$0.5} & $+0.1$\,{\scriptsize$\pm$0.5} & $+0.4$\,{\scriptsize$\pm$1.0} & $-0.5$\,{\scriptsize$\pm$0.3} & 99.10 & 45.3\\
neighbour distance, top-$B$ & $\mathbf{-9.0}$\,{\scriptsize$\pm$0.9} & $\mathbf{-7.4}$\,{\scriptsize$\pm$1.1} & $\mathbf{-3.0}$\,{\scriptsize$\pm$0.5} & $-0.6$\,{\scriptsize$\pm$1.3} & $\mathbf{-5.0}$\,{\scriptsize$\pm$0.4} & 98.82 & 69.7\\
random & $\mathbf{-6.3}$\,{\scriptsize$\pm$2.1} & $\mathbf{-6.7}$\,{\scriptsize$\pm$0.8} & $\mathbf{-4.6}$\,{\scriptsize$\pm$0.6} & $\mathbf{-1.8}$\,{\scriptsize$\pm$1.0} & $\mathbf{-4.8}$\,{\scriptsize$\pm$0.5} & 96.20 & 174.7\\
\bottomrule
\end{tabular}
}\\[4pt]
\resizebox{\linewidth}{!}{\begin{tabular}{lrrrrrrr}
\toprule
 & \multicolumn{4}{c}{test accuracy at labels} & & \multicolumn{2}{c}{pool at budget}\\
\cmidrule(lr){2-5}\cmidrule(lr){7-8}
 & 512 & 1{,}024 & 1{,}536 & 2{,}048 & mean & correct & silent\\
\midrule
full workflow & 50.8 & 68.6 & 77.6 & 83.2 & & 94.02 & 204.3\\
\midrule
\multicolumn{8}{l}{\emph{}}\\
no outlier mixup & $\mathbf{-1.3}$\,{\scriptsize$\pm$0.8} & $-2.6$\,{\scriptsize$\pm$3.7} & $\mathbf{-1.2}$\,{\scriptsize$\pm$1.0} & $+0.4$\,{\scriptsize$\pm$0.8} & $\mathbf{-1.2}$\,{\scriptsize$\pm$0.9} & 94.32 & 185.7\\
Cluster-Margin style & $-1.0$\,{\scriptsize$\pm$2.0} & $-2.3$\,{\scriptsize$\pm$3.4} & $-0.5$\,{\scriptsize$\pm$1.4} & $-1.2$\,{\scriptsize$\pm$2.9} & $-1.2$\,{\scriptsize$\pm$1.9} & 93.86 & 187.3\\
neighbour distance, top-$B$ & $\mathbf{-8.1}$\,{\scriptsize$\pm$2.0} & $\mathbf{-8.4}$\,{\scriptsize$\pm$1.0} & $\mathbf{-5.8}$\,{\scriptsize$\pm$0.1} & $\mathbf{-3.7}$\,{\scriptsize$\pm$1.1} & $\mathbf{-6.5}$\,{\scriptsize$\pm$0.9} & 90.85 & 265.3\\
random & $\mathbf{-5.1}$\,{\scriptsize$\pm$1.6} & $\mathbf{-5.5}$\,{\scriptsize$\pm$2.5} & $\mathbf{-4.4}$\,{\scriptsize$\pm$1.1} & $\mathbf{-4.3}$\,{\scriptsize$\pm$3.3} & $\mathbf{-4.8}$\,{\scriptsize$\pm$1.5} & 88.98 & 215.7\\
\bottomrule
\end{tabular}
}
\caption{Chips (top) and Cleaning (bottom), three seeds; layout as in \cref{tab:acq}.}
\label{tab:cross}
\end{table}

\subsection{What the training recipe contributes}
\label{sec:mixoe}

\begin{table*}[t]
\centering\footnotesize
\setlength{\tabcolsep}{4pt}
\begin{tabular}{lrrrrrrr}
\toprule
 & \multicolumn{4}{c}{test accuracy at labels} & & \multicolumn{2}{c}{pool at budget}\\
\cmidrule(lr){2-5}\cmidrule(lr){7-8}
 & 256 & 512 & 768 & 1{,}280 & mean & correct & silent\\
\midrule
full workflow & 73.5 & 91.9 & 95.7 & 96.1 & & 99.91 & 2.0\\
\midrule
\multicolumn{8}{l}{\emph{training variants, gated selection}}\\
no outlier mixup & $-2.5$\,{\scriptsize$\pm$2.9} & $-0.1$\,{\scriptsize$\pm$1.9} & $+0.2$\,{\scriptsize$\pm$0.9} & $-0.2$\,{\scriptsize$\pm$0.5} & $-0.6$\,{\scriptsize$\pm$1.0} & 99.91 & 1.6\\
no mixup & $-2.7$\,{\scriptsize$\pm$4.9} & $+0.7$\,{\scriptsize$\pm$3.4} & $+0.7$\,{\scriptsize$\pm$1.0} & $+0.7$\,{\scriptsize$\pm$1.1} & $+0.0$\,{\scriptsize$\pm$1.7} & 99.81 & 4.7\\
no label smoothing & $\mathbf{-2.7}$\,{\scriptsize$\pm$1.4} & $-0.3$\,{\scriptsize$\pm$3.3} & $\mathbf{-1.0}$\,{\scriptsize$\pm$0.7} & $-0.7$\,{\scriptsize$\pm$0.7} & $\mathbf{-1.2}$\,{\scriptsize$\pm$0.9} & 99.77 & 5.7\\
neither mixup (smoothing kept) & $-1.3$\,{\scriptsize$\pm$2.1} & $+1.8$\,{\scriptsize$\pm$2.0} & $+0.5$\,{\scriptsize$\pm$1.1} & $\mathbf{+1.0}$\,{\scriptsize$\pm$0.6} & $+0.5$\,{\scriptsize$\pm$0.8} & 99.84 & 3.7\\
outlier exposure instead & $+0.3$\,{\scriptsize$\pm$5.4} & $-2.6$\,{\scriptsize$\pm$3.1} & $\mathbf{-5.4}$\,{\scriptsize$\pm$2.8} & $\mathbf{-3.1}$\,{\scriptsize$\pm$1.7} & $\mathbf{-4.6}$\,{\scriptsize$\pm$2.9} & 97.43 & 0.0\\
web images as outliers & $+0.7$\,{\scriptsize$\pm$2.6} & $-0.3$\,{\scriptsize$\pm$3.0} & $-0.7$\,{\scriptsize$\pm$0.3} & $+0.2$\,{\scriptsize$\pm$1.0} & $-0.1$\,{\scriptsize$\pm$1.1} & 99.81 & 4.7\\
network re-initialised each round & $-2.5$\,{\scriptsize$\pm$5.0} & $+0.7$\,{\scriptsize$\pm$2.9} & $\mathbf{-2.1}$\,{\scriptsize$\pm$1.0} & $-0.5$\,{\scriptsize$\pm$0.5} & $-0.9$\,{\scriptsize$\pm$1.4} & 99.93 & 1.3\\
head rows of known SKUs kept & $+2.6$\,{\scriptsize$\pm$4.4} & $+1.7$\,{\scriptsize$\pm$3.2} & $-0.3$\,{\scriptsize$\pm$0.9} & $-0.1$\,{\scriptsize$\pm$0.6} & $+0.7$\,{\scriptsize$\pm$1.6} & 99.92 & 1.7\\
\bottomrule
\end{tabular}

\caption{Training variants on Bars with gated selection; layout as in \cref{tab:acq} (five seeds without outlier
mixup, three otherwise).}
\label{tab:train}
\end{table*}

We had believed that mixing training crops with outlier images was what made a fixed confidence gate usable.
On Bars the data do not show it (\cref{tab:train}). Without the outlier-mixup term the gate empties after
$791\pm20$ labels instead of $761\pm28$, with the same system accuracy (99.91\%) and as many silent errors (1.6 against 2.0) at the budget, and the
paired difference in test accuracy is $-0.1\pm1.9$ points at 512 labels and $+0.2\pm0.9$ at 768; at 256 labels
it is $-2.5\pm2.9$, which neither shows a benefit nor rules one out. Training with neither kind of mixup, that
is with cross-entropy and label smoothing alone, gives a workflow that stops at $740\pm10$ labels and is, at
the full budget, $1.0\pm0.6$ points \emph{more} accurate than the full recipe. Label smoothing is the one
component whose removal costs accuracy on Bars (about one point at 768 and 1{,}024 labels), and it also empties the gate
early, at 693 labels, with more silent errors. Classic outlier exposure, which pushes pure outlier images
towards the uniform distribution, did poorly in the one configuration we tried on Bars. With web images as outliers we found no difference beyond the equivalence margin.

On the larger pools outlier mixup does help, early. On Chips, removing it costs $4.2\pm1.7$ points at 512
labels and $2.5\pm1.0$ at 1{,}024; at 2{,}048 labels the two are equivalent by our criterion, and the pool is
99.5--99.6\% correct at the budget either way. The early effect on Chips is large enough to survive a
conventional 95\% interval with three seeds. On Cleaning the cost is $1.3\pm0.8$ points at
512 labels and $1.2\pm1.0$ at 1{,}536, and not distinguishable at the other two counts. So the two larger pools show an early accuracy gain from the term, and we have no evidence that it changes
where the workflow ends up. Pool size, number of SKUs and batch size change together between the datasets, so
we cannot say which of them the gain depends on, and we ran the no-budget stopping ablation on Bars only. These are comparisons of whole
workflows: removing a loss term changes the classifier and, through the gate, the crops that are labelled next.

Two further controls concern the warm start. Restarting from the pretrained weights every round delays the
empty gate from 761 to $915\pm25$ labels, and keeping the head rows of already-known SKUs when new ones arrive
makes no detectable difference.

\subsection{Detecting the crops that need a label}
\label{sec:detect}

Offline, we ask how well each score separates unlabelled crops whose current prediction is wrong from those
whose prediction is right, by the area under the ROC curve over the unlabelled crops of a round, averaged over
rounds and seeds. The gate enters as a continuous score, $\min(p_1/0.4,\,(p_1-p_2)/0.1)$.

No score is consistently best (\cref{tab:detect}). In the first three rounds on Bars the cosine distance to the
nearest labelled crop and to the nearest class prototype are ahead of the softmax scores (0.84--0.85 against
0.80 for any error, 0.77--0.78 against 0.68--0.71 for crops of SKUs not yet discovered). On Chips the order is
reversed by a small amount (0.85 for margin and maximum probability, 0.83 for the two distances), and on
Cleaning the best scores of both kinds are at 0.73. For errors of any kind, entropy and energy are below maximum
probability and margin in these rounds on all three datasets; for crops of undiscovered SKUs they are slightly
ahead on Bars. Training without outlier mixup changes the early any-error numbers by 0.01 or less for maximum
probability, margin and the two distances and by at most 0.03 for energy, and the undiscovered-SKU numbers by up
to 0.04. After the third round the scores in the table separate the remaining errors less well on Chips
(0.71--0.75) and Cleaning, which is the offline face of the silent errors of \cref{sec:coverage}; on Bars the
distance scores improve (0.87--0.90). These are means over rounds and seeds in which both classes occur.

Where feature distance is the better detector, on Bars, it is still the worse selection rule
(\cref{sec:acq}). A ranking is judged over the whole pool, a batch by what its $B$ crops teach together; one
possible explanation is that the crops distance ranks first are redundant or unrepresentative of the pool,
which we did not measure. Passing the same
ranking through $k$-means removes most of the deficit ($-1.9$ points at 256 labels instead of $-12.9$) but
does not beat the confidence gate.

\begin{table}[t]
\centering\footnotesize
\setlength{\tabcolsep}{3.5pt}
\begin{tabular}{lrrr}
\toprule
score & Bars & Chips & Cleaning\\
\midrule
maximum probability & 0.80 / 0.69 & 0.85 / 0.76 & 0.73 / 0.67\\
margin & 0.81 / 0.68 & 0.85 / 0.75 & 0.72 / 0.65\\
gate score & 0.80 / 0.69 & 0.85 / 0.75 & 0.73 / 0.66\\
entropy & 0.79 / 0.71 & 0.82 / 0.76 & 0.72 / 0.67\\
energy & 0.77 / 0.71 & 0.80 / 0.73 & 0.69 / 0.65\\
distance to nearest labelled crop & 0.84 / 0.78 & 0.83 / 0.74 & 0.73 / 0.68\\
distance to nearest class mean & 0.85 / 0.77 & 0.83 / 0.74 & 0.73 / 0.67\\
\bottomrule
\end{tabular}

\caption{Area under the ROC curve for separating wrongly from rightly predicted unlabelled crops in the first
three rounds of the gated workflow (all errors~/ crops of undiscovered SKUs only).}
\label{tab:detect}
\end{table}

\section{Discussion and limitations}
\label{sec:discussion}

\paragraph{What coverage is, and is not.}
Coverage is a progress signal. It costs nothing beyond the forward pass the workflow already makes, it needs no
validation labels during a project, and on the two exhaustively labelled benchmarks it is on average within 0.3 points of
the fraction of the pool that is correctly labelled, and never more than 1.5 points away, once 30\% of the pool
is labelled. It is not an accuracy
guarantee. By \cref{eq:identity} it overstates system accuracy exactly when silent errors outnumber unnecessary
flags, which is what happens in the first rounds on Bars and for most of the run on Cleaning; on Chips it
understates it early, and a small gap
can hide two large errors that cancel. A reader of the progress bar cannot know the direction of the early bias
on a new pool, and should know that a coverage threshold tuned for a quality target on one
pool did not deliver that target on a harder one. In these replays a threshold of 0.999 left under 1\% of the
pool wrong in every run, at the price of labelling two thirds of the harder pool.

\paragraph{The empty gate is a stopping point, not a fixed point.}
The gate drains, but the last part of the tail is slow and not monotone: a retrained classifier can flag
crops that the previous one accepted, two of three Chips runs were still flagging a few crops per round
when we ended them after 59 and 60 rounds, and a run continued past its first empty gate flagged crops again. Between 99\% coverage
and the empty gate lie more than half of all training rounds in every run that emptied the gate. Whether the tail is worth it is
a cost decision that \cref{tab:stop} makes explicit; on the benchmarks it buys a few tenths of a point of pool
accuracy.

\paragraph{Silent errors and auditing.}
The crops that remain wrong at the stop are few, and a small random audit is a weak instrument for finding
them: at the error rates we observe on Bars and Chips, an audit of 100 auto-labelled crops sees no error at all
in most projects. Most of these crops are also misclassified, with the same wrong label, by a classifier
trained with full supervision on the rest of the pool, far more often than other crops the workflow found
difficult. Whether they are ambiguous products, shared model
bias or mislabelled references we could not determine without re-annotation.

\paragraph{What did not matter.}
We expected the outlier-mixup term to be what makes a fixed confidence gate usable. On Bars, the one pool where
we tested this, it is not: a
classifier trained without mixup of either kind drives the same gate to the same place. What the term does buy is
accuracy in the early rounds on the two larger pools. We also expected feature-distance scores to matter. They
rank wrong predictions better than softmax scores on Bars only, and top-$B$ selection by them is less
label-efficient on all three pools. The Bars ablations point to the simple parts: a fixed gate on confidence and
margin, some diversity inside the gate in the first rounds, and a warm-started network that is retrained every
round.

\paragraph{Limitations.}
All results are replays on labelled data with one architecture and one pretraining. Simulated annotators are
never wrong and never slow, so we measure labels, not minutes, and we do not measure how annotators respond to
the progress signal. Stopping thresholds were chosen on one dataset and tested on two; both are from the same
domain. Cleaning differs from the benchmarks in category, size and collection policy at once, so its results
cannot be attributed to the hardness of its crops alone, and its selection mechanism was the workflow under test. The simulation departs from the deployed system in small ways that we list in the supplementary
material (a larger batch on Chips, a first batch drawn at random, our own $k$-means). The pool is closed: every
crop belongs to a target SKU, whereas a real shelf also contains products that should be rejected.

{\small
\bibliographystyle{ieeenat_fullname}
\bibliography{refs}
}
\clearpage
\appendix
\section{Training and simulation details}
\label{sec:supp-details}

\begin{table}[h]
\centering\footnotesize\setlength{\tabcolsep}{3pt}
\begin{tabular}{ll}
\toprule
backbone & TResNet-M, ImageNet-21k pretraining, blur-pool\\
head & linear, re-initialised when the SKU list changes\\
input & $224\times224$ crops\\
epochs per round & 30 (1 warm-up, cosine decay)\\
optimiser & Lion, lr $3.3\times10^{-4}$, weight decay 0.03\\
 & $\beta=(0.95, 0.98)$, batch 64, bfloat16 autocast\\
loss & cross-entropy, label smoothing 0.1; mixup;\\
 & outlier mixup with $r\sim\mathrm{Beta}(1,1)$\\
outliers & 16{,}384 COCO train2017 images\\
gate & strict $(0.4, 0.1)$; relaxed $(0.6, 0.2)$\\
batch & $k$-means, $k=\min(B,|\mathcal{F}|)$, L2-normalised features\\
\bottomrule
\end{tabular}
\caption{Settings shared by all runs unless an ablation says otherwise.}
\label{tab:hparams}
\end{table}

\paragraph{Differences from the deployed system.}
The replay follows the production code, with these exceptions. (i)~The first batch is drawn at random, and is
the same for every method with the same seed. (ii)~Chips uses a batch of 256, not 128, to bound the cost of the
simulation. (iii)~$k$-means is our own GPU implementation (Lloyd iterations from $k$ random crops). (iv)~Crops are held in GPU memory and not read through the production data loader; the augmentations and the
way they are drawn (one random draw per batch of 64) are the same. (v)~Softmax scores are computed in 32-bit floating point from stored logits. (vi)~Outliers are public COCO images; production draws them from 100{,}000 web images, and an ablation with web
images is reported. (vii)~Once a project holds 4{,}096 or more labels the production code changes how a round is
trained: a five-phase curriculum over hard and easy crops when the SKU list is unchanged, and a linear-probe
phase before fine-tuning when it has changed. No replay in this paper reaches that size, so every round here is
the plain 30-epoch fine-tune that production uses below the threshold. (viii)~The
coverage we report is the raw fraction $1-|F_t|/N$; the production display rescales and clips it so that it reads
100\% when a handful of crops remain.

\section{Predictions recorded before the experiments}
\label{sec:supp-pred}
We recorded six predictions privately before any run; they were not publicly registered. We list them with their outcomes, including the ones that failed.

\begin{enumerate}
\item \emph{Outlier mixup narrows the gate at equal accuracy: the natural stop on Bars comes 50--120 labels
earlier, with test accuracy at matched labels within one point.} Direction right, size smaller: 30 labels
earlier on Bars, and the accuracy difference is within noise at every label count but inside the one-point margin only at the
full budget. We did not predict the
early accuracy gain on Chips and Cleaning.
\item \emph{The gated workflow is within one point of top-$B$ margin, entropy and least-confidence sampling up
to its natural stop and is not better; random sampling is more than three points worse at 512 labels on Bars.}
Wrong for entropy and least confidence, which are 8--10 points behind at 256 labels. Not refuted for margin,
whose intervals are too wide to show equivalence. For random sampling the estimate agrees ($-4.4\pm2.7$), with an interval that reaches down to $-1.7$.
\item \emph{Feature-only selection discovers SKUs at least as fast early and is worse in test accuracy at 768
labels on Bars.} Half right: every method but $k$-means alone (76.7 of 77) finds every SKU by the budget (we did not compare
early discovery), $k$-means alone is 3.1 points behind at 768 labels, and
nearest-neighbour distance is 1.0 behind, within noise.
\item \emph{Distance to the labelled set detects novel-SKU crops better than maximum softmax probability, and
known-SKU errors no better.} True on Bars for novel crops, where it is also better for known-SKU errors; not
so on Chips or Cleaning, where the two scores are within 0.02 of each other.
\item \emph{System accuracy is at least coverage minus two points after the first three rounds on every dataset;
on Bars the natural stop has system accuracy of at least 97\% with silent errors remaining.} The first part
is false on Cleaning, where coverage exceeds system accuracy by up to 7.6 points after the third round. The
second part holds (99.87\%, 3.2 silent errors).
\item \emph{On Chips and Cleaning some SKUs remain undiscovered at the natural stop.} False: every SKU in the
pool was found in every run of the gated workflow used for stopping, already by the time coverage reached 99\%.
\end{enumerate}

\section{Definitions used in the analyses}
\label{sec:supp-defs}

\paragraph{Stopping rules.}
All rules are evaluated after the classifier of round $t$ has scored the pool; $U_t$ is the set of unlabelled
crops, $p_1(x)$ the top softmax probability and $\hat{y}_t(x)$ the predicted SKU. A rule stops at the first
round at which its condition holds, and the labels counted are those collected up to that round. Pool error at
the stop gives every unlabelled crop, flagged or not, the model's label; the effort does not include a human
pass over the crops still flagged.
\emph{Coverage}: $C_t\ge c$ with the two-tier gate of \cref{alg:loop}; \emph{strict-gate coverage} counts the
crops flagged by the strict tier only. \emph{Maximum} and \emph{mean uncertainty}: $\max_{x\in U_t}(1-p_1(x))\le u$
and the mean of the same quantity. \emph{Confidence deficit}: $\frac{1}{N}\sum_{x\in U_t}(1-p_1(x))\le u$, a
fixed-threshold adaptation of the confidence-based criterion of~\cite{vlachos2008stopping}, which watches for a
drop and not for a level. \emph{Batch accuracy}: the share of the batch labelled before round $t$ on which the
previous classifier's prediction was right, at least $a$. \emph{Prediction change}: the share of $U_t$ on which
$\hat{y}_t\ne\hat{y}_{t-1}$, at most $d$. \emph{Agreement}: Cohen's $\kappa$ between $\hat{y}_t$ and
$\hat{y}_{t-1}$ over the whole pool at least $k$ for three consecutive rounds. \emph{No new SKU}: $k$ consecutive
batches without a SKU not seen before. \emph{Fixed labelled fraction}: $|\mathcal{L}_t|\ge fN$.
Thresholds come from a fixed grid for each rule (for coverage: 0.9, 0.95, 0.97, 0.98, 0.99, 0.995, 0.998,
0.999, 1); the one kept is the grid value with the lowest mean label count on Bars among those for which every
Bars seed fires on target. The grid is coarse, which limits how finely rules can be ranked. A coverage rule
computed with the relaxed tier alone selects the same stopping rounds as the two-tier rule at the 1\% target and
is omitted. The \emph{oracle} stops at the first round whose pool error is at or below the target; later rounds
can exceed it again.

\paragraph{Detection.}
Positives are unlabelled crops whose current prediction is wrong (any error), or unlabelled crops of a SKU not
yet in the label set (undiscovered), against the unlabelled crops predicted correctly. Scores are oriented so
that a higher value means more likely wrong. A round of a seed enters the mean only if both classes are present,
so late rounds, and undiscovered-SKU numbers in particular, rest on few crops. The table omits two scores that
were never the best: maximum logit and the mean distance to the five nearest labelled crops; the latter is
clearly worse than the nearest-neighbour distance early on (0.65 against 0.84 on Bars).

\paragraph{Out-of-fold reference and audit.}
The four groups of \cref{tab:oof} are collected over all seeds and are not a partition: a crop can be caught in
one run and resolved in another. The audit probability is computed for each seed from its own counts of
auto-labelled crops and silent errors, assumes that the auditor is always right, and is then averaged.

\section{Additional results}
\label{sec:supp-results}

\begin{table}[h]
\centering\footnotesize
\setlength{\tabcolsep}{2.5pt}
\resizebox{\linewidth}{!}{\begin{tabular}{lrrrrrrr}
\toprule
 & & \multicolumn{2}{c}{Bars (tuned)} & \multicolumn{2}{c}{Chips} & \multicolumn{2}{c}{Cleaning}\\
\cmidrule(lr){3-4}\cmidrule(lr){5-6}\cmidrule(lr){7-8}
rule & thr. & lab. & err. & lab. & err. & lab. & err.\\
\midrule
coverage $\geq c$ & 0.95 & 23 & 2.3 & 21 & 2.4 & 47 & \textbf{6.0}$^{2}$\\
strict-gate coverage $\geq c$ & 0.97 & 21 & 3.0 & 22 & 2.0 & 43 & \textbf{8.0}$^{3}$\\
max.\ uncertainty $\leq u$~\cite{zhu2008multi} & 0.9 & 21 & 2.7 & 26 & 1.2 & 47 & \textbf{5.7}$^{2}$\\
mean uncertainty $\leq u$~\cite{zhu2008multi} & 0.15 & 25 & 1.6 & 25 & 1.5 & 50 & \textbf{4.6}$^{2}$\\
confidence deficit $\leq u$, after~\cite{vlachos2008stopping} & 0.15 & 23 & 2.3 & 22 & 2.0 & 40 & \textbf{9.8}$^{3}$\\
batch accuracy $\geq a$~\cite{zhu2008multi} & 0.5 & 22 & 2.2 & 11 & \textbf{8.3}$^{3}$ & 26 & \textbf{20.1}$^{3}$\\
prediction change $\leq d$~\cite{zhu2008multi} & 0.1 & 21 & 3.0 & 14 & \textbf{5.5}$^{3}$ & 34 & \textbf{13.0}$^{3}$\\
agreement $\kappa \geq k$, 3 rounds~\cite{bloodgood2009stabilizing} & 0.9 & 28 & 0.6 & 20 & 2.5 & 36 & \textbf{11.6}$^{3}$\\
no new SKU for $k$ batches & 1 & 22 & 2.3 & 25 & 1.3 & 38 & \textbf{10.6}$^{3}$\\
fixed labelled fraction & 0.16 & 21 & 3.0 & 17 & 3.9 & 18 & \textbf{29.1}$^{3}$\\
\bottomrule
\end{tabular}
}
\caption{As \cref{tab:rules}, for a target of at most 5\% of the pool wrong.}
\label{tab:rules5}
\end{table}

\begin{figure*}[h]
\centering
\includegraphics[width=0.8\linewidth]{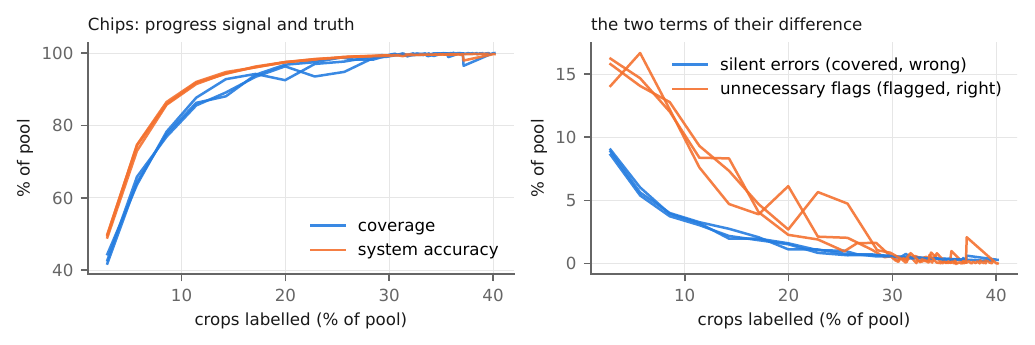}\\
\includegraphics[width=0.8\linewidth]{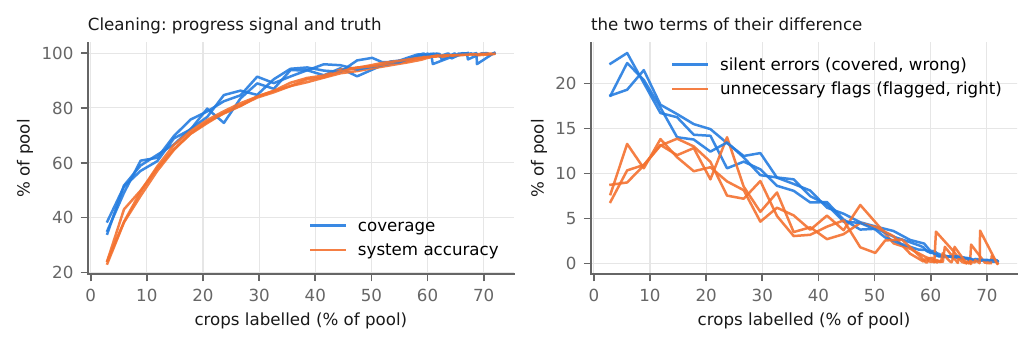}
\caption{As \cref{fig:traj}, for Chips (top) and Cleaning (bottom), three seeds each. Two of the Chips runs
were ended before their gate emptied and are drawn to their last round.}
\label{fig:traj-more}
\end{figure*}

\begin{figure*}[h]
\centering
\includegraphics[width=0.4\linewidth]{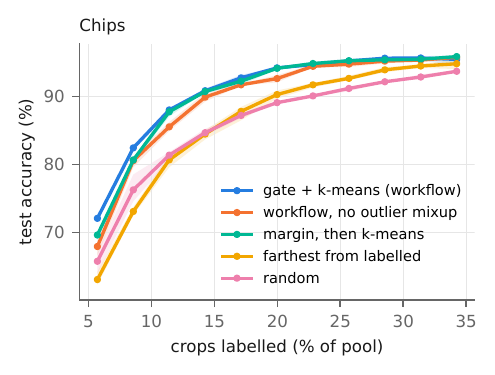}\hfill
\includegraphics[width=0.4\linewidth]{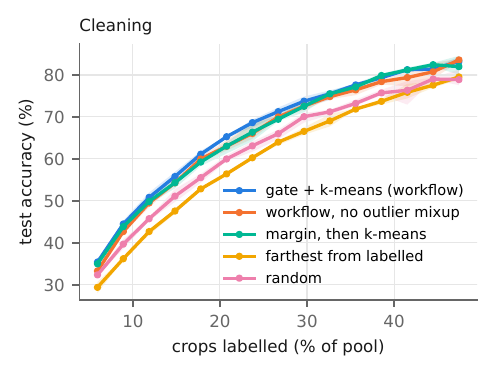}
\caption{Test accuracy against labelling effort for Chips (left) and Cleaning (right), mean of three seeds;
neither gated arm reaches its natural stop inside the budget.}
\label{fig:acq-more}
\end{figure*}

\end{document}